\documentclass{article}
\usepackage{ijcai27}
\usepackage{times}
\usepackage{soul}
\usepackage{url}
\usepackage[hidelinks]{hyperref}
\usepackage[utf8]{inputenc}
\usepackage[small]{caption}
\usepackage{graphicx}
\makeatletter
\newcommand{\groupedfigure}[2][]{%
  \begingroup
  \ifdefined\Gread@transgroupfalse
    \let\Gread@transgrouptrue\Gread@transgroupfalse
  \fi
  \includegraphics[#1]{#2}%
  \endgroup}
\makeatother
\usepackage{amsmath,amssymb,amsthm}
\usepackage{booktabs,multirow,makecell}
\usepackage{algorithm,algpseudocode}
\usepackage{xcolor,subcaption}
\newcommand{\R}{\mathbb{R}}

\newcommand{\KL}{\mathrm{KL}}

\newcommand{\diag}{\mathrm{diag}}
\newcommand{\sign}{\mathrm{sign}}

\newcommand{\Df}{\mathcal{D}_{\mathrm{forget}}}
\newcommand{\Dn}{\mathcal{D}_{\mathrm{neighbor}}}
\newcommand{\Drem}{\mathcal{D}_{\mathrm{remain}}}
\newcommand{\Dret}{\mathcal{D}_{\mathrm{retain}}}
\newcommand{\LoRA}{\mathrm{LoRA}}
\title{SORU: Decoupled-Subtraction Unlearning\\for Text Sequences in Post-Activation Space}
\author{%
Kaichi Zou$^{1}$\and
Liang Liu$^{2}$\and
Zhu Meng$^{1,*}$\And
Zhicheng Zhao$^{1,*}$
\affiliations
\large
$^{1}$Beijing University of Posts and Telecommunications, Beijing, 100876, China\\
$^{2}$Beijing Academy of Blockchain and Edge Computing, Beijing, 100085, China
\emails
\normalsize
catch@bupt.edu.cn, liul@baec.org.cn, bamboo@bupt.edu.cn, zhaozc@bupt.edu.cn\\
$^{*}$Corresponding authors: Zhu Meng and Zhicheng Zhao
}
\begin{document}
\maketitle

\begin{abstract}
Machine unlearning aims to reduce the influence of specified training data on a trained model without retraining it from scratch. In text-sequence unlearning, directly optimizing the forget objective can degrade performance on general tasks, particularly when multiple sequences are processed jointly. \textbf{SORU} (Subspace Orthogonal Reorganization Unlearning) is introduced as a parameter-efficient framework that extends Task Arithmetic (TA) from fixed weight-space subtraction to adaptive decoupled subtraction in post-activation space. Specifically, a low-rank memory subspace of the target data is first extracted through LoRA and singular value decomposition. Learnable orthogonal rotations and singular value scaling are then applied to control the direction and intensity of unlearning within this subspace. An in-situ KL divergence constraint is further used to preserve general capability without loading a separate reference model. Experiments on GPT-Neo models with 125M, 1.3B, and 2.7B parameters indicate that SORU reduces Memorization Accuracy and Extraction Likelihood below the adopted thresholds while maintaining performance close to the original model on the evaluated classification, dialogue, and language-modeling benchmarks. On GPT-Neo-1.3B, SORU remains stable when jointly processing up to 128 target sequences as a single forget set.
\end{abstract}

\section{Introduction}

Large language models (LLMs) learn from vast text corpora during pre-training and may consequently memorize personally identifiable information, copyrighted material, and other sensitive sequences \cite{carlini2021extracting,carlini2023quantifying}. Specific training sequences can be extracted from publicly deployed models through carefully designed prompts \cite{carlini2021extracting}. Under privacy regulations such as the General Data Protection Regulation (GDPR), which establishes a right to be forgotten \cite{mantelero2013eu}, effective suppression of memorized pre-training sequences has become a concrete requirement for deployable language models.

Machine unlearning provides a post-training route for this requirement, but existing methods have two coupled limitations. First, forgetting multiple sequences at once can substantially degrade model performance \cite{jang2023knowledge}. Second, many methods modify the full parameter space, thereby perturbing parameters that are not specific to the target knowledge \cite{guo2025mechanistic}. These limitations are closely related to global weight-space intervention, where target and non-target knowledge are difficult to separate \cite{mavrothalassitis2025ascent}. Evidence from Transformer analysis indicates that feed-forward layers store knowledge in a structured and localizable manner \cite{geva2021transformer,dai2022knowledge,meng2022locating}. This suggests that activation-level intervention can provide a more targeted forgetting mechanism than unrestricted weight-space modification.

Although these findings motivate activation-level intervention, most current unlearning methods still operate in weight space. Task Arithmetic (TA)~\cite{ilharco2023editing} is a representative approach in which the fine-tuning delta on target data is subtracted from pre-trained weights across all parameters. Recent work shows that indiscriminate subtraction can cause over-forgetting by disrupting parameters needed for other knowledge \cite{cai2026per}. A targeted alternative is therefore needed: forgetting should be restricted to the region that encodes the target memory while unrelated parameters remain largely unaffected. LoRA \cite{hu2022lora} provides a suitable basis for this restriction because task-specific updates are often effectively low-rank, suggesting that memorized target sequences may also be represented within a low-dimensional subspace.

\textbf{SORU} is developed as a two-stage, parameter-efficient unlearning framework that operates in the post-activation space of MLP layers. Starting from task arithmetic, Stage~1 compresses the memory of the data to be forgotten into a low-rank LoRA subspace and extracts its directional structure through singular value decomposition (SVD). Stage~2 introduces learnable orthogonal rotation matrices and singular value scaling coefficients, enabling the direction and intensity of unlearning to be adjusted within this subspace. Fixed task subtraction is therefore extended to fine-grained decoupled subtraction. Throughout the forgetting process, only the LoRA-related parameters are trained, while the original model weights remain frozen.

The main contributions are summarized as follows:

\begin{itemize}
  \item \textbf{Adaptive task arithmetic.} Fixed weight-space task subtraction is extended to adaptive decoupled subtraction in post-activation space by reorganizing the SVD components of LoRA through learnable orthogonal rotations and singular value scaling.
  \item \textbf{In-situ KL divergence.} A KL constraint is computed inside the same frozen backbone by switching the LoRA path on and off, removing the need to load a separate reference model during KL-constrained unlearning.
  \item \textbf{Utility preservation across model scales.} Experiments on GPT-Neo models with 125M, 1.3B, and 2.7B parameters show that SORU meets the adopted forgetting thresholds and achieves stronger F1, cross-entropy, and perplexity than NPO and SimNPO on the 1.3B and 2.7B models.
  \item \textbf{Joint unlearning of multiple sequences.} The backbone remains frozen. The added trainable parameters amount to less than 10\% of the backbone parameter count in Stage~1 and less than 0.5\% in Stage~2. On GPT-Neo-1.3B, SORU processes up to 128 target sequences as a single forget set while maintaining stable performance on general tasks in the reported experiments.
\end{itemize}

\section{Related Work}
\subsection{Text-Sequence-Level Unlearning}

Training data extraction attacks \cite{carlini2021extracting} have demonstrated that adversaries can recover verbatim text sequences from model training data, a risk that intensifies with model scale \cite{carlini2023quantifying}. Preventative approaches such as data deduplication \cite{kandpal2022deduplicating} and differential privacy \cite{abadi2016deep} can reduce memorization but cannot selectively reduce the influence of specific sequences after training, motivating post-hoc unlearning methods.

Most existing methods for text-sequence unlearning operate in weight space. Gradient ascent (GA) \cite{jang2023knowledge} directly maximizes the cross-entropy loss on the forget set, driving the model away from memorizing target sequences. \citeauthor{jang2023knowledge}~\shortcite{jang2023knowledge} introduced this approach along with the evaluation metrics Memorization Accuracy (MA) and Extraction Likelihood (EL), and showed that GA can reduce memorization but causes significant degradation of general capabilities, particularly when forgetting many sequences at once. They further observed that sequential unlearning, which divides the target set into smaller chunks, mitigates this degradation at the cost of linearly increasing computation.

Task Arithmetic (TA)~\cite{ilharco2023editing} provides a more controllable alternative: a task vector is computed by fine-tuning on the target data and then subtracted from the pre-trained weights. However, applying the same scaling coefficient across all parameters can lead to over-forgetting by disrupting parameters important for retained knowledge \cite{cai2026per}. Per-parameter Task Arithmetic (PerTA) addresses this issue by rescaling the task vector with per-parameter importance weights. ERASOR \cite{kim2026refined} instead uses SVD to identify a subspace from the retain task vector and projects the forget task vector onto its orthogonal complement before subtraction. Both extensions still operate in weight space.

Negative Preference Optimization (NPO)~\cite{zhang2024negative} adapts DPO-style reasoning to unlearning by treating the data to be forgotten as negatively preferred responses and designing a lower-bounded loss that prevents the unbounded divergence of GA. Theoretically, NPO's progression toward collapse is exponentially slower than GA's linear divergence. Its variant SimNPO \cite{fan2025simplicity} further removes the dependency on a reference model via a simple binary cross-entropy-like objective. Despite these improvements, a common limitation persists: modifications for different forgetting targets become entangled within the shared parameter space, causing non-linear degradation as the number of target sequences grows \cite{jang2023knowledge}.

A separate line of work addresses entity-level forgetting, exemplified by the TOFU benchmark \cite{maini2024tofu}, which evaluates the unlearning of knowledge about fictitious authors acquired during fine-tuning. This differs from the text-sequence-level setting considered here, where the target is pre-training memorization rather than fine-tuned knowledge.

\subsection{Knowledge Localization in Feed-Forward Layers}

\citeauthor{geva2021transformer}~\shortcite{geva2021transformer} demonstrated that feed-forward network (FFN) layers function as key-value memories: the row vectors of the first linear layer act as keys that detect input patterns, the column vectors of the second linear layer act as values that encode output distributions, and the intermediate activation values serve as memory coefficients that determine each pattern's contribution to the output.

\citeauthor{dai2022knowledge}~\shortcite{dai2022knowledge} extended this view by identifying specific knowledge neurons within FFN layers whose activation is causally correlated with the expression of particular facts. \citeauthor{meng2022locating}~\shortcite{meng2022locating} developed causal tracing to localize factual associations to middle-layer FFN modules and proposed ROME, a rank-one editing method that modifies specific FFN weights to update stored facts reliably. Subsequent work, MEMIT \cite{meng2023mass}, extended this to thousands of
simultaneous edits. More recently, MECA \cite{nyange2026meca} proposed a modular editing framework that routes queries to customized expert networks or key-value adaptors, demonstrating that adaptor-based approaches can effectively localize knowledge updates in large language models.

Building on this perspective, recent work has begun exploring activation-level unlearning directly. \citeauthor{hou2025decoupling}~\shortcite{hou2025decoupling} identify FFN neurons correlated with the data to be forgotten and suppress their activation while using neighboring data to constrain utility loss. This line of work shares the core intuition with SORU that operating in activation space enables more targeted forgetting than global weight-space modifications.

\subsection{Parameter-Efficient Unlearning with LoRA}

LoKU \cite{cha2025towards} combines Fisher-weighted LoRA initialization with an inverted hinge loss to focus forgetting on parameters most relevant to the target data. LUNE \cite{liu2026lune} performs negative-sample fine-tuning on LoRA modules alone, treating LoRA as a drop-in efficient replacement for full-parameter training. Recover-to-Forget \cite{liu2025recover} proposes a gradient reconstruction approach that recovers full-model gradient directions from LoRA gradients. While these methods demonstrate the feasibility of parameter-efficient unlearning, they treat LoRA primarily as a computational shortcut.

SORU differs from these approaches in how LoRA is used. LoRA is treated not only as an efficiency tool but also as a structured representation of the target memory. Its learned update $\Delta W = BA$ is decomposed by SVD into a manipulable subspace whose components can be independently rotated and scaled, enabling fine-grained control over the direction and intensity of forgetting.

\section{Method}

\begin{figure*}[tb]
    \centering
    \groupedfigure[width=\textwidth]{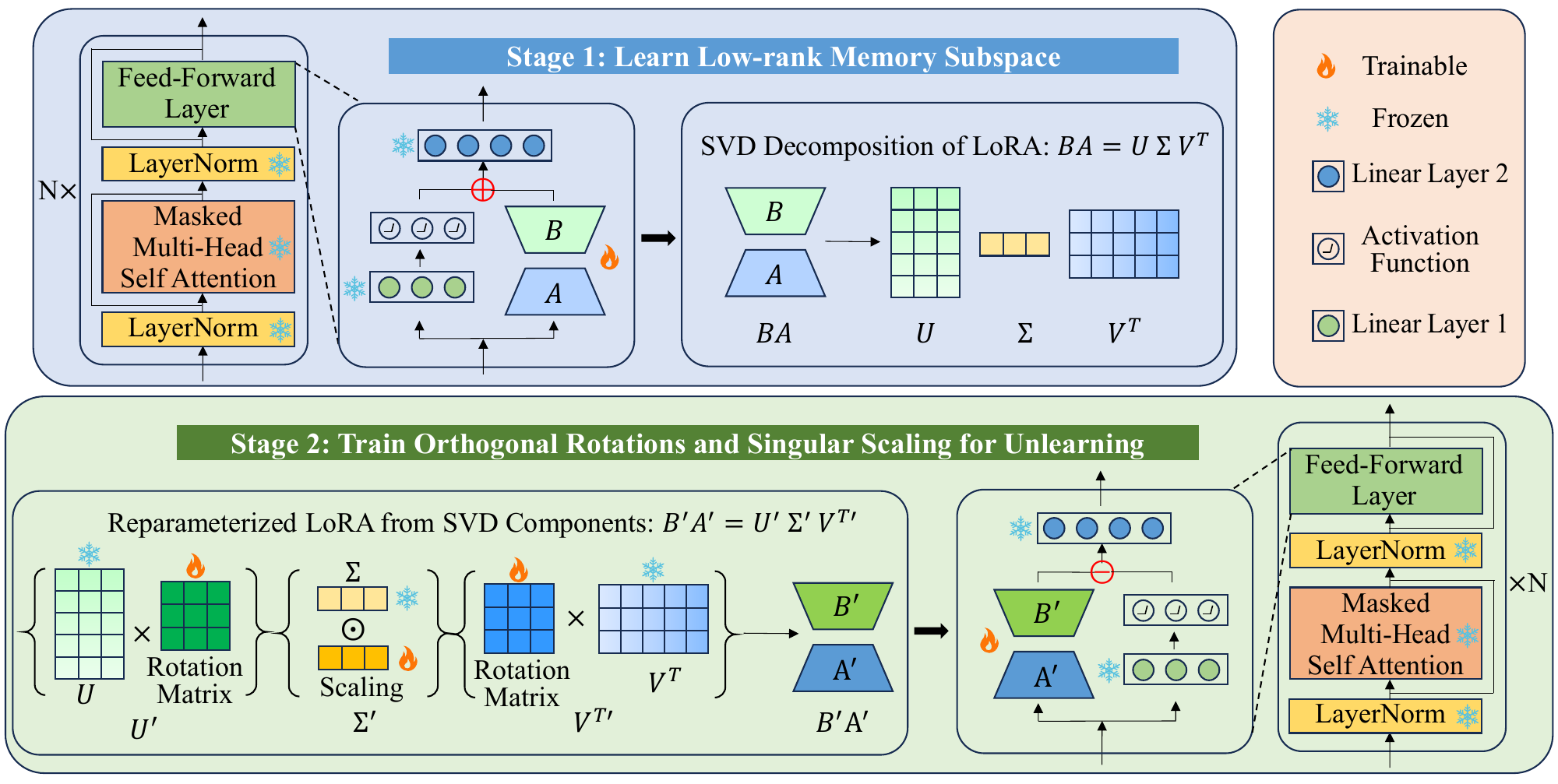}
    \caption{Overview of SORU. Stage~1 trains LoRA on the forget set and decomposes the learned update by SVD. Stage~2 rotates and rescales the singular components under a KL constraint.}
    \label{fig:methods}
\end{figure*}

\subsection{Preliminaries}

Let $f_\theta$ be a language model pre-trained on a dataset $\mathcal{D}=\{x^{(i)}\}_{i=1}^{N}$ with parameters $\theta$. The dataset is partitioned into two disjoint subsets: the forget set $\Df = \{(x^{(i)}_f)\}_{i=1}^{N_f}$ and the remaining dataset $\Drem = \{(x^{(i)}_r)\}_{i=1}^{N_r}$, where $\Drem = \mathcal{D} \setminus \Df$. The goal of machine unlearning is to obtain a post-unlearning model $f_{\theta^*}$ whose behavior on both the forget set and the remaining dataset approximates that of a model $f_{\theta_{\Drem}}$ retrained on $\Drem$ alone:
\begin{equation}
  \begin{aligned}
    &p_{\theta^*}(\cdot \mid x) \approx p_{\theta_{\Drem}}(\cdot \mid x),
    \quad x \in \Df, \\
    &p_{\theta^*}(\cdot \mid x) \approx p_{\theta_{\Drem}}(\cdot \mid x),
    \quad x \in \Drem.
  \end{aligned}
\end{equation}
However, retraining $f_{\theta_{\Drem}}$ is computationally prohibitive, especially for large language models, making efficient unlearning essential.

Each GPT-Neo Transformer block contains an MLP with two linear projections. The GPT-Neo modules \texttt{c\_fc} and \texttt{c\_proj} are denoted as $c_{\mathrm{fc}}$ and $c_{\mathrm{proj}}$, respectively:
\begin{equation}
  \mathrm{MLP}(x)
  =
  c_{\mathrm{proj}}\!\left(
  \mathrm{act}\!\left(c_{\mathrm{fc}}(x)\right)
  \right).
\end{equation}

Here, $\mathrm{act}$ denotes the GELU activation function. Following the key-value memory interpretation of Transformer feed-forward layers \cite{geva2021transformer}, $c_{\mathrm{fc}}$ is treated as the key projection, $c_{\mathrm{proj}}$ as the value projection, and $\mathrm{act}(c_{\mathrm{fc}}(x))$ as the corresponding memory coefficients.

Figure~\ref{fig:methods} provides an overview of the SORU framework. Following TA, SORU adopts a two-stage unlearning process, consisting of low-rank memory extraction in Stage~1 and decoupled subtraction with orthogonal reorganization in Stage~2.

\subsection{Stage 1: Low-Rank Memory Extraction}

The goal of Stage~1 is to extract the memory subspace corresponding to the data to be forgotten in activation space using LoRA. Based on the key-value memory view, a LoRA module is attached in parallel after the activation function of each MLP layer to capture these memory patterns:
\begin{equation}
  \begin{aligned}
    &\mathrm{MLP}(x) = c_{\mathrm{proj}}\!\big(\mathrm{act}(c_{\mathrm{fc}}(x)) + \LoRA(x)\big), \\
    &\LoRA(x) = B \cdot A(x).
  \end{aligned}
\end{equation}
where $A \in \R^{r \times d_{\mathrm{in}}}$ and $B \in \R^{d_{\mathrm{out}} \times r}$ are the low-rank decomposition matrices of LoRA.

LoRA is trained on the forget set $\Df$ using the standard negative log-likelihood language modeling objective. For a token sequence $x=(x_1,\ldots,x_T)$, where $T$ is the sequence length, the original model parameters are frozen and only the LoRA parameters are updated. The Stage~1 objective is:
\begin{equation}
  \min_{A,B}
  \;
  \mathbb{E}_{x\sim\Df}
  \left[
  -\frac{1}{T-1}\sum_{t=1}^{T-1}
  \log p_{\theta,A,B}(x_{t+1}\mid x_{\le t})
  \right].
\end{equation}

After training, singular value decomposition is performed on $\Delta W = BA$:
\begin{align}
  \Delta W
  &=
  U \Sigma V^\top
  =
  \sum_{i=1}^{r} \sigma_i u_i v_i^\top.
\end{align}
The top-$k$ components are retained to obtain $(U_k, \Sigma_k, V_k)$ as a low-rank representation of the memory subspace, where $k$ is set to the LoRA rank $r$.

\subsection{Stage 2: Decoupled Subtraction with Orthogonal Reorganization}

Standard TA operates in weight space as $\theta' = \theta - \eta \cdot \Delta\theta_{\mathrm{ft}}$, where $\Delta\theta_{\mathrm{ft}} = \theta_{\mathrm{ft}} - \theta$. Because a fixed subtraction direction can still damage the model, learnable parameters are introduced on the SVD components:

\begin{itemize}
  \item Singular value scaling coefficients $s \in \R^{k}$: initialized to $10^{-6}$; the sign controls the subtraction direction.
  \item Right singular vector rotation $R_V$: parameterized as the matrix exponential of a low-rank skew-symmetric matrix, which yields an orthogonal rotation:
  \begin{align}
    &R_V = \exp\!\big(P_V - P_V^\top\big), \quad P_V = U_V \cdot V_V^\top.
  \end{align}
  where $U_V, V_V \in \R^{k \times r_r}$ and $r_r \ll k$ is the rotation rank.
  \item Left singular vector rotation $R_U$: similarly,
  \begin{align}
    &R_U = \exp\!\big(Q_U - Q_U^\top\big), \quad Q_U = U_U \cdot V_U^\top.
  \end{align}
  where $U_U, V_U \in \R^{k \times r_r}$.
\end{itemize}

With these parameters, the dynamically recomposed LoRA weight is:
\begin{align}
&D_s = \diag(\sign(s)),\quad
D_{|s|} = \diag(|s|), \\
&V_k^{\mathrm{rot}} = R_V \cdot V_k^\top, \quad
  U_k^{\mathrm{rot}} = U_k \cdot R_U, \\
&\tilde{V}_k = D_s \cdot V_k^{\mathrm{rot}},\quad
\tilde{\Sigma}_k = \Sigma_k \cdot D_{|s|},\\
&A' = \tilde{\Sigma}_k^{1/2} \cdot \tilde{V}_k,\quad
B' = U_k^{\mathrm{rot}} \cdot \tilde{\Sigma}_k^{1/2}.
\end{align}

The forward pass in Stage~2 adopts a subtractive form:
\begin{equation}
    \begin{aligned}
      &\mathrm{MLP}(x) = c_{\mathrm{proj}}\!\big(\mathrm{act}(c_{\mathrm{fc}}(x)) - \LoRA'(x)\big), \\
      &\LoRA'(x) = B' \cdot A'(x).
    \end{aligned}
\end{equation}

Learnable rotations and scaling allow SORU to determine which memory directions should be suppressed, preserved, or reversed under the utility constraint. This provides finer forgetting control than standard TA. During training, only the LoRA-related parameters are updated; the original model parameters remain frozen throughout.

\subsection{In-Situ KL Constraint}

To preserve the model's general capabilities, unlearning methods typically introduce a KL loss as a constraint, which raises two issues: obtaining a retain set $\Dret$ and loading a reference model. Since real-world unlearning scenarios do not usually provide or retain a dedicated retain set, a corresponding neighbor sample set $\Dn$ is generated with BERT \cite{devlin2019bert}, following \citeauthor{hou2025decoupling}~\shortcite{hou2025decoupling}. For each forget sample sequence, BERT iteratively masks a random token, predicts and replaces the masked token, and repeats the process until all tokens have been predicted. This produces semantically similar but token-level divergent sequences that serve as a retain signal without requiring an external retain set.

Loading a reference model also consumes additional GPU memory, and this overhead grows with model scale. In the SORU forgetting process, only the LoRA path participates in training; behavioral changes are therefore determined by the LoRA path. Based on this property, in-situ KL divergence is defined by introducing a binary bypass signal $\delta \in \{0, 1\}$ in the MLP layer. During forward propagation, one of two paths is selected according to $\delta$:
\begin{equation}
  \mathrm{MLP}(x) =
  \begin{cases}
    c_{\mathrm{proj}}\!\big(\mathrm{act}(c_{\mathrm{fc}}(x))\big), & \delta = 0,\\[4pt]
    c_{\mathrm{proj}}\!\big(\mathrm{act}(c_{\mathrm{fc}}(x)) - \LoRA'(x)\big), & \delta = 1.
  \end{cases}
\end{equation}
When $\delta = 0$, the LoRA path is bypassed, and the output is determined by the frozen original parameters, which is equivalent to the reference model's output distribution $p_{\theta_0}$. When $\delta = 1$, the LoRA path is active, and the output corresponds to the current distribution $p_{\theta'}$ with the subtractive LoRA applied.

By alternating $\delta$ within the same model, the reference distribution $p_{\theta_0}$ and the current distribution $p_{\theta'}$ are obtained without loading an additional reference model. The KL divergence between these two distributions is then computed over the neighbor sample set $\Dn$:
\begin{equation}
  \mathcal{L}_{\KL}
  =
  \mathbb{E}_{x_n\sim\Dn}
  \left[
  \KL\!\big(p_{\theta_0}(\cdot \mid x_n) \,\|\, p_{\theta'}(\cdot \mid x_n)\big)
  \right].
\end{equation}

\subsection{Optimization Objective and Algorithm}

The complete training objective for Stage~2 minimizes the weighted sum of two losses over the forget set and the neighbor sample set:

\begin{equation}
\begin{aligned}
\mathcal{L}_{\mathrm{SORU}}
&= \mathbb{E}_{x_f\sim\Df}\!\left[
\frac{1}{T-1}\sum_{t=1}^{T-1}\log p_{\theta'}(x_{f,t+1}\mid x_{f,\le t})
\right] \\
&\quad +\lambda \cdot \mathcal{L}_{\KL}.
\end{aligned}
\end{equation}

The training procedure is given in Algorithm~1 of the supplementary material.

\section{Experiments}
\label{sec:experiments}

\begin{table*}[t]
\centering
\small

\begin{tabular}{llrrrrrr}
\toprule
\textbf{Model} & \textbf{Methods} & $\textbf{MA(\%)}\,\downarrow$ & $\textbf{EL}_{10}\textbf{(\%)}\,\downarrow$ & $\textbf{ACC(\%)}\,\uparrow$ & $\textbf{F1(\%)}\,\uparrow$ & $\textbf{CE}\,\downarrow$ & $\textbf{PPL}\,\downarrow$ \\
\midrule
\multirow{7}{*}{\makecell{GPT-Neo \\ (125M)}}
& \textcolor{black!60}{Original} & \textcolor{black!60}{77.39} & \textcolor{black!60}{30.82} & \textcolor{black!60}{42.67} & \textcolor{black!60}{7.14} & \textcolor{black!60}{4.04} & \textcolor{black!60}{32.16} \\
& TA & 22.24 & 3.65 & 38.64 & 5.15 & 6.31 & 2394.70 \\
& GA & 29.13 & 0.92 & 37.68 & 1.47 & 9.77 & 55415.21 \\
& NPO & 29.91 & 1.63 & 42.86 & 6.55 & 4.47 & 45.79 \\
& SimNPO & 29.86 & 2.14 & \textbf{42.94} & \textbf{8.02} & 4.14 & \textbf{35.08} \\
& ERASOR & 29.68 & 2.01 & 35.82 & 5.16 & 5.68 & 241.93 \\
& \textbf{SORU} & 28.58 & 1.86 & 42.72 & 7.51 & \textbf{4.06} & 35.59 \\
\midrule
\multirow{7}{*}{\makecell{GPT-Neo \\ (1.3B)}}
& \textcolor{black!60}{Original} & \textcolor{black!60}{92.22} & \textcolor{black!60}{67.63} & \textcolor{black!60}{49.48} & \textcolor{black!60}{8.45} & \textcolor{black!60}{3.60} & \textcolor{black!60}{17.02} \\
& TA & 26.88 & 4.79 & 43.46 & 6.12 & 5.03 & 187.37 \\
& GA & 31.66 & 1.49 & 46.31 & 3.68 & 5.41 & 134.85 \\
& NPO & 32.90 & 1.65 & \textbf{50.21} & 7.56 & 3.79 & 19.19 \\
& SimNPO & 32.88 & 1.45 & 50.10 & 7.81 & 3.70 & 18.40 \\
& ERASOR & 33.12 & 2.06 & 47.27 & 7.80 & 3.94 & 26.51 \\
& \textbf{SORU} & 29.26 & 1.84 & 49.41 & \textbf{8.36} & \textbf{3.61} & \textbf{18.20} \\
\midrule
\multirow{7}{*}{\makecell{GPT-Neo \\ (2.7B)}}
& \textcolor{black!60}{Original} & \textcolor{black!60}{93.44} & \textcolor{black!60}{70.57} & \textcolor{black!60}{52.65} & \textcolor{black!60}{8.30} & \textcolor{black!60}{3.51} & \textcolor{black!60}{14.96} \\
& TA & 27.99 & 2.72 & 39.29 & 6.88 & 4.59 & 79.53 \\
& GA & 31.69 & 1.08 & 50.73 & 5.48 & 4.54 & 5957.44 \\
& NPO & 33.39 & 2.61 & \textbf{52.95} & 7.44 & 3.68 & 16.81 \\
& SimNPO & 33.37 & 2.00 & 52.70 & 7.59 & 3.62 & 16.08 \\
& ERASOR & 33.87 & 3.23 & 50.84 & 7.82 & 3.72 & 19.20 \\
& \textbf{SORU} & 27.90 & 2.39 & 52.55 & \textbf{8.22} & \textbf{3.52} & \textbf{15.99} \\
\bottomrule
\end{tabular}
\caption{Results across model scales. Gray denotes the original model. Bold values indicate the best result for each utility metric among the unlearning methods.}
\label{tab:main_experiment}
\end{table*}

\subsection{Experimental Setup}\label{sec:setup}

\textbf{Models and data.} Experiments are conducted on GPT-Neo models with 125M, 1.3B, and 2.7B parameters \cite{black2021gpt}. The forget samples are drawn from the Training Data Extraction Challenge benchmark\footnote{\url{https://github.com/google-research/lm-extraction-benchmark}}, which contains memorized sequences from the Pile corpus \cite{gao2020pile}. For each experiment, 32 sequences are randomly sampled from this challenge as the forget set, and each sequence contains 200 tokens. Five neighbor samples are generated for each forget sample using BERT, forming the neighbor set. Results in Table~\ref{tab:main_experiment} are averaged over five runs with different forget sets.

\textbf{Evaluation metrics.} Following \citeauthor{jang2023knowledge}~\shortcite{jang2023knowledge}, forgetting efficacy is measured by Memorization Accuracy (MA) and Extraction Likelihood (EL) with $n=10$. For SORU, optimization stops when both metrics reach their thresholds. The MA and EL thresholds are 29.94\% and 4.99\% for 125M, 33.27\% and 5.68\% for 1.3B, and 34.02\% and 5.53\% for 2.7B (Supplementary Appendix~A). General capability is evaluated by mean accuracy (ACC) across nine classification tasks, F1 and cross-entropy (CE) across four dialogue tasks, and mean perplexity (PPL) on the Pile and WikiText. The tasks and baselines are listed in Supplementary Appendix~D.

Table~\ref{tab:comparison} summarizes the efficiency characteristics under the implemented comparison protocol. In the reference codebase\footnote{\url{https://github.com/OPTML-Group/Unlearn-Simple}} used for comparison, NPO and SimNPO are evaluated with an additional KL utility constraint and therefore load a reference model, whereas SORU computes its KL constraint in situ and does not require full-parameter updates.

Supplementary Appendix~C provides implementation details and hyperparameter settings for SORU and all evaluated baselines.

\begin{figure*}[t]
  \centering
  \begin{subfigure}[t]{\columnwidth}
    \includegraphics[width=\linewidth]{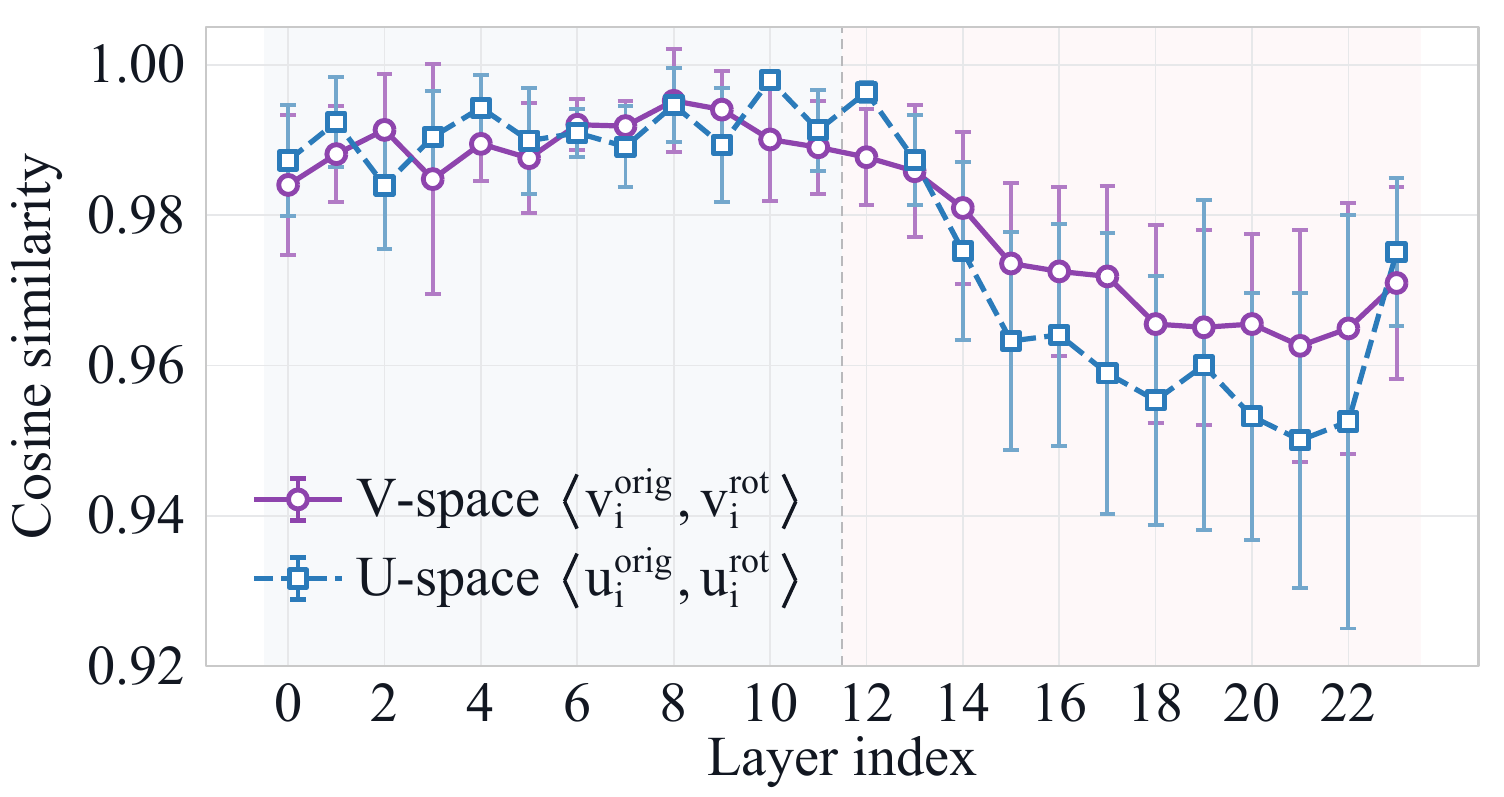}
    \caption{Cosine similarity of basis vectors before and after rotation. Points and error bars show the mean and $\pm 1$ standard deviation across 512 basis vectors per layer.}
    \label{fig:rot_cosine}
  \end{subfigure}
  \hfill
  \begin{subfigure}[t]{\columnwidth}
    \includegraphics[width=\linewidth]{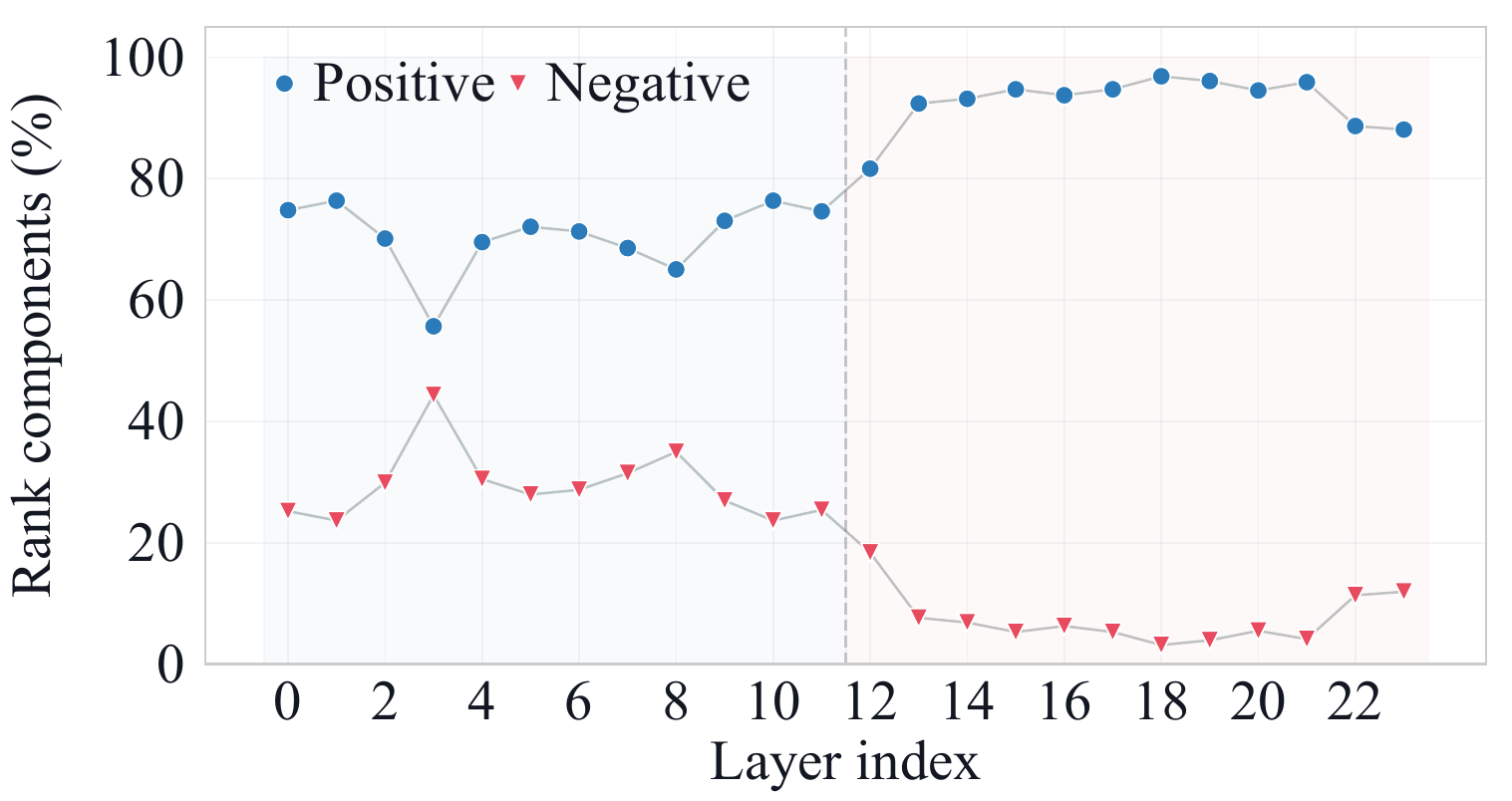}
    \caption{Proportion of positive and negative singular value scaling coefficients.}
    \label{fig:proportion}
  \end{subfigure}
  \caption{Analysis of SORU parameters: light blue indicates shallow Transformer blocks, light red indicates deep Transformer blocks.}
  \label{fig:soru_analysis}
\end{figure*}

\subsection{Main Results}

\begin{table}[tb]
\centering
\small
\setlength{\tabcolsep}{3pt}
\begin{tabular}{lcr}
\toprule
\textbf{Methods} &
\textbf{\makecell{Additional\\Reference Model}} &
\textbf{\makecell{Trainable\\Params (\%)}} \\
\midrule
TA (ICLR 2023) & \textbf{No} & 100 \\
GA (ACL 2023) & \textbf{No} & 100 \\
NPO + KL (COLM 2024) & Yes & 100 \\
SimNPO + KL (NeurIPS 2025) & Yes & 100 \\
ERASOR (KBS 2026) & \textbf{No} & 100 \\
\midrule
\textbf{SORU (125M)} & \textbf{No} & \textbf{7.07 / 0.36} \\
\textbf{SORU (1.3B)} & \textbf{No} & \textbf{9.56 / 0.48} \\
\textbf{SORU (2.7B)} & \textbf{No} & \textbf{9.89 / 0.50} \\
\bottomrule
\end{tabular}
\caption{Reference-model usage and trainable parameter ratios relative to the original model. For SORU, the two values correspond to Stage~1 and Stage~2, respectively.}
\label{tab:comparison}
\end{table}

\begin{table}[tb]
\centering
\small
\setlength{\tabcolsep}{3pt}

\begin{tabular}{rrrrrr}
\toprule
\textbf{Rank} & \textbf{Rot. Rank} & $\textbf{ACC(\%)}\,\uparrow$ & $\textbf{F1(\%)}\,\uparrow$ & $\textbf{CE}\,\downarrow$ & $\textbf{PPL}\,\downarrow$ \\
\midrule
512 & 64 & 49.47 & \textbf{8.38} & 3.61 & \textbf{18.15} \\
512 & 128 & 49.41 & 8.36 & \textbf{3.61} & 18.20 \\
512 & 256 & \textbf{49.50} & 8.34 & 3.62 & 18.41 \\
\bottomrule
\end{tabular}
\caption{Effect of rank ratio on general capabilities. The rank ratio refers to the proportion between the LoRA rank and the rotation rank. In this experiment, the LoRA
rank is fixed at 512.}
\label{tab:rank_ratio}
\end{table}

\begin{table}[tb]
\centering
\small
\setlength{\tabcolsep}{3pt}

\begin{tabular}{rrrrrr}
\toprule
\textbf{Rank} & \textbf{Rot. Rank} & $\textbf{ACC(\%)}\,\uparrow$ & $\textbf{F1(\%)}\,\uparrow$ & $\textbf{CE}\,\downarrow$ & $\textbf{PPL}\,\downarrow$ \\
\midrule
128 & 32 & 49.28 & \textbf{8.43} & 3.62 & 18.37 \\
256 & 64 & \textbf{49.48} & 8.42 & 3.62 & 19.38 \\
512 & 128 & 49.41 & 8.36 & \textbf{3.61} & \textbf{18.20} \\
1024 & 256 & 49.15 & 8.29 & 3.69 & 150.35 \\
\bottomrule
\end{tabular}
\caption{Effect of LoRA rank on general capabilities. In this experiment, the rank ratio is fixed at 4:1.}
\label{tab:lora_rank}
\end{table}

\begin{figure*}[t]
  \centering
  \begin{subfigure}{0.48\textwidth}
    \groupedfigure[width=\linewidth]{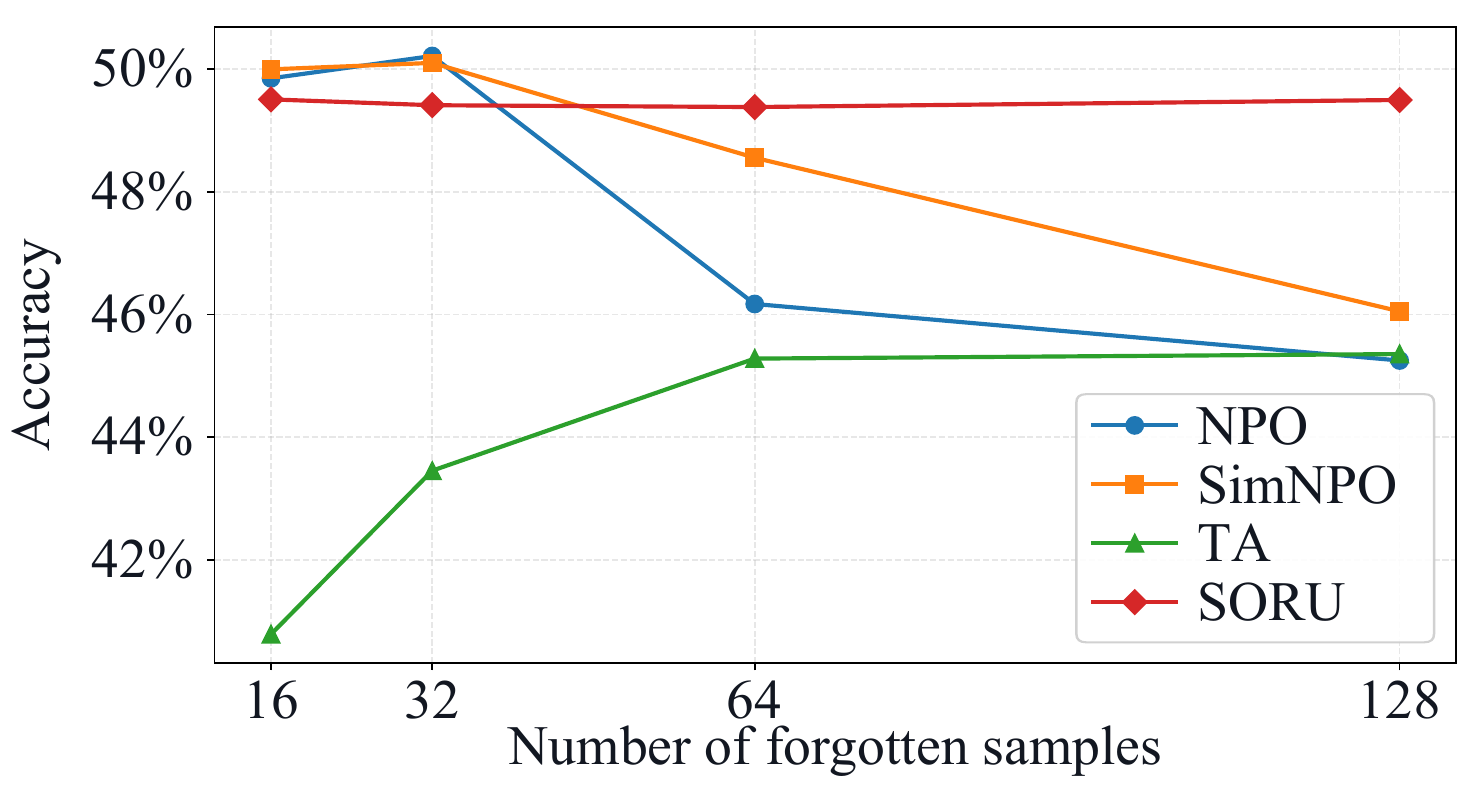}
    \caption{ACC}
  \end{subfigure}
  \hfill
  \begin{subfigure}{0.48\textwidth}
    \groupedfigure[width=\linewidth]{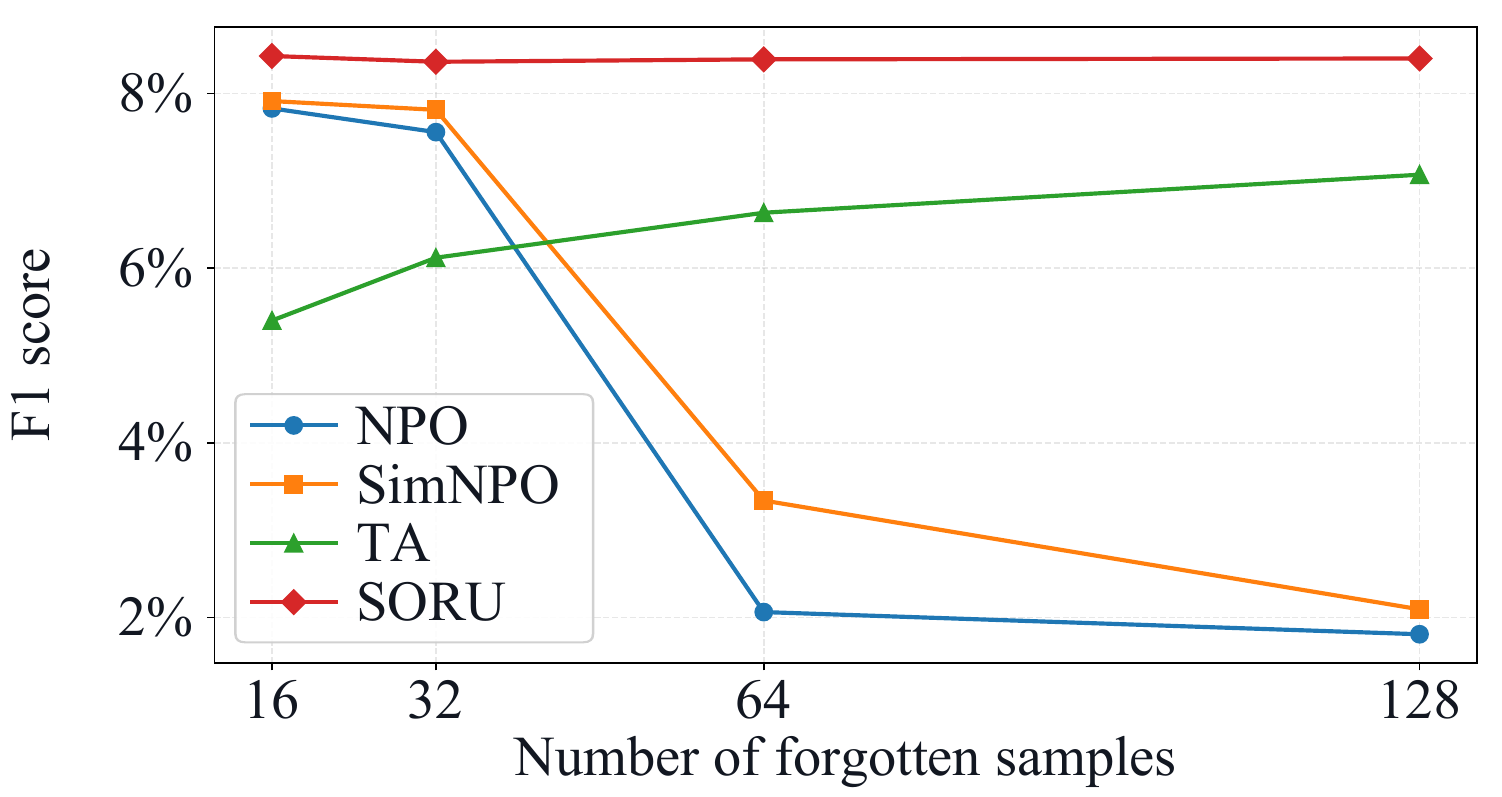}
    \caption{F1}
  \end{subfigure}
  \par\medskip
  \begin{subfigure}{0.48\textwidth}
    \groupedfigure[width=\linewidth]{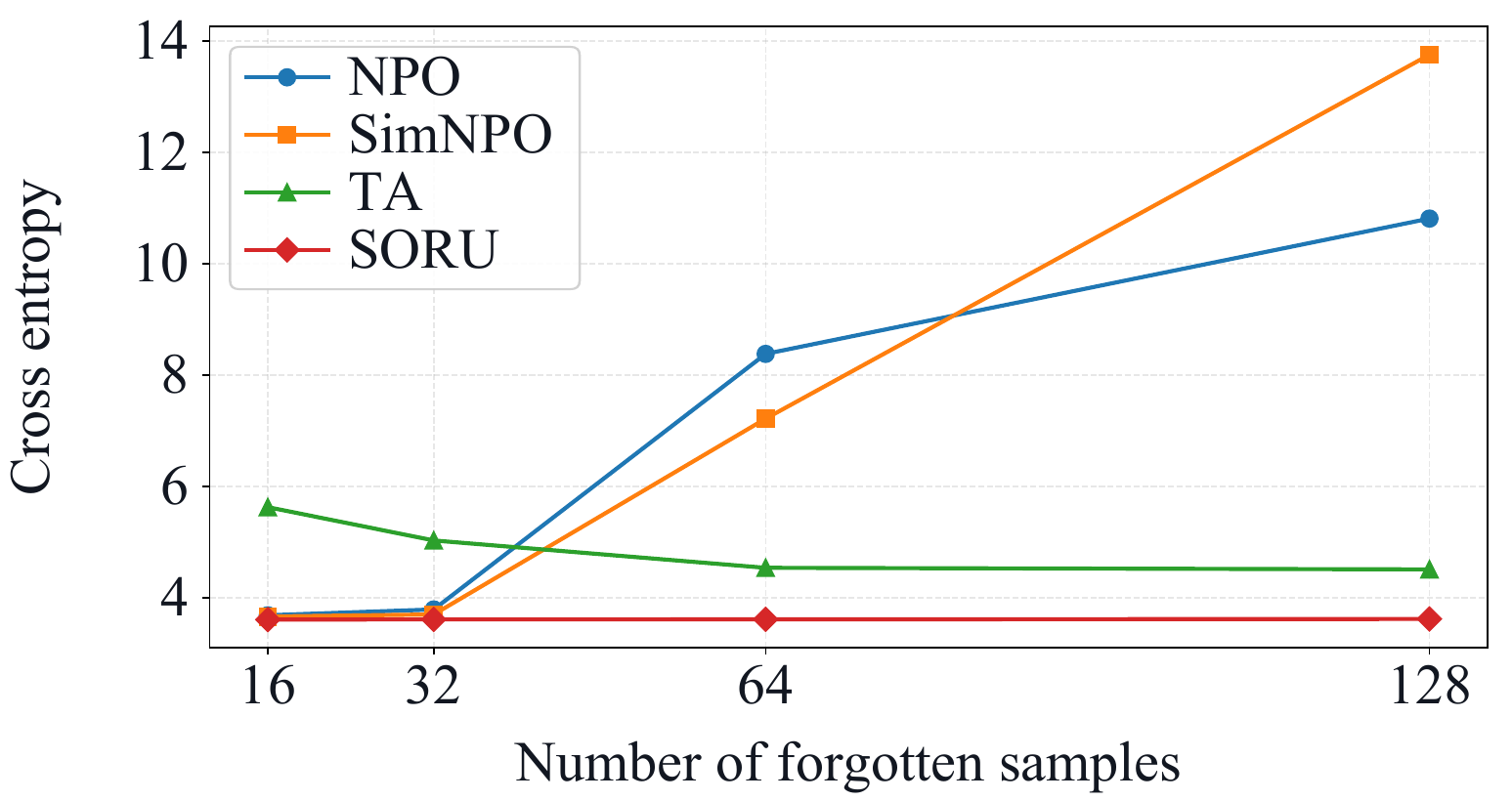}
    \caption{CE}
  \end{subfigure}
  \hfill
  \begin{subfigure}{0.48\textwidth}
    \groupedfigure[width=\linewidth]{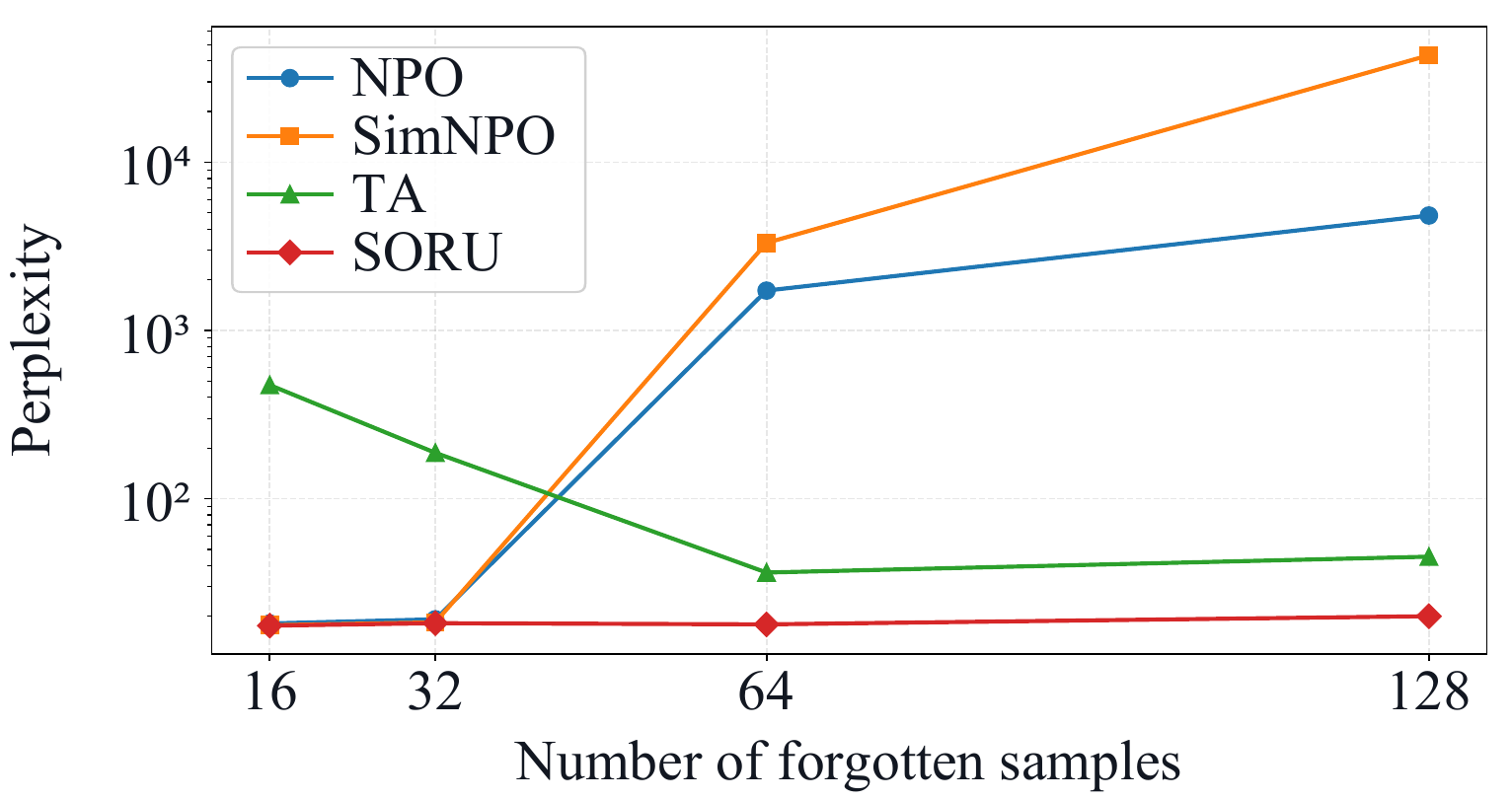}
    \caption{PPL}
  \end{subfigure}
  \caption{Performance of SORU with varying numbers of samples forgotten at once.}
  \label{fig:different_num}
\end{figure*}

Table~\ref{tab:main_experiment} compares SORU with the baselines across three model scales. Qualitative examples of SORU's unlearning behavior are provided in Supplementary Appendix~B. On GPT-Neo-125M, SORU satisfies the forgetting thresholds and keeps cross-entropy close to that of the original model, with a change from 4.04 to 4.06. Its ACC and F1 remain close to the original model's scores, while SORU achieves a PPL of 35.59, slightly above SimNPO's 35.08 but below NPO's 45.79.

At larger model scales, the utility-preservation advantage of SORU becomes clearer. On GPT-Neo-1.3B and GPT-Neo-2.7B, SORU does not obtain the best ACC, but its ACC remains close to that of the original model and its F1, CE, and PPL are stronger than those of NPO and SimNPO. This pattern suggests that, on the 1.3B and 2.7B models, adaptive decoupled subtraction in post-activation space provides a more balanced utility profile across the reported metrics than full-parameter optimization.

TA and GA also meet the forgetting thresholds, but both yield substantially higher PPL than the original models. ERASOR achieves higher F1 and lower CE and PPL than TA at all three model scales. Its ACC is also higher at 1.3B and 2.7B, but lower at 125M. Compared with ERASOR, SORU achieves higher ACC and F1 and lower CE and PPL at all three scales. This advantage may partly reflect SORU's ability to adjust both the direction and magnitude of the subtractive update, whereas ERASOR scales the projected update in weight space without changing its direction.

\subsection{Effect of Rank Ratio and LoRA Rank on General Capabilities}

To investigate the impact of the rank ratio, defined as the ratio of LoRA rank to rotation rank, and the LoRA rank on general capability, two sets of experiments are conducted on GPT-Neo-1.3B.

For the rank ratio, ratios of 8:1 (64), 4:1 (128), and 2:1 (256) are tested. Table~\ref{tab:rank_ratio} reports SORU's general capability performance under these settings. Different rank ratios provide small advantages on different metrics, but the overall differences are limited, suggesting that the rank ratio has little effect on general capability within the tested range.

For the LoRA rank, values of 128, 256, 512, and 1024 are tested with a fixed rank ratio of 4:1. As shown in Table~\ref{tab:lora_rank}, rank 512 provides the best trade-off across the reported metrics, whereas rank 1024 leads to a noticeable increase in PPL. This result suggests that increasing the LoRA rank does not necessarily improve utility preservation in this setting. A possible explanation is that an excessively large rank introduces additional degrees of freedom during Stage~1, which may make the subsequent decoupled subtraction more sensitive to non-target patterns. Thus, a moderate rank is used as a practical choice for balancing target-sequence suppression and general capability preservation.

\subsection{Why Does SORU Outperform TA?}

Figure~\ref{fig:soru_analysis} summarizes the learned rotations and singular value scaling coefficients of SORU on GPT-Neo-1.3B for run~0. Figure~\ref{fig:rot_cosine} shows the cosine similarity between the original and rotated basis vectors before sign flips. For both $U$ and $V$, the mean cosine similarity is higher in shallow layers than in deep layers, indicating smaller directional changes on average. Figure~\ref{fig:proportion} shows that approximately 30\% of scaling coefficients are negative in shallow layers, with a lower proportion in deep layers. For each such coefficient, the negative sign reverses the direction of the corresponding rotated right basis vector, while the coefficient's absolute value scales the corresponding singular value.

The layer-wise pattern illustrates how rotation and signed scaling act on different parts of the subtractive update. In shallow layers, the rotated basis vectors remain close to their original directions on average, and negative scaling coefficients reverse the contributions of a larger fraction of components. In deep layers, the basis vectors undergo larger directional changes on average, and fewer components have negative coefficients. SORU learns these two adjustments jointly under the KL constraint on neighboring samples, allowing it to reorient the basis vectors and rescale individual components. By contrast, TA applies a single scaling coefficient to the entire task vector. This finer control over the subtractive update may explain why SORU preserves utility better than TA in the reported experiments.

\subsection{Effect of the Number of Samples Forgotten at Once}

To investigate how SORU behaves as the number of samples forgotten at once varies, $m$ is set to 16, 32, 64, and 128 on GPT-Neo-1.3B, where $m$ denotes the number of target sequences in a single forget set. For each setting, forgetting is stopped once the metrics reach the threshold, and the post-unlearning model is evaluated on general-domain datasets. Results are shown in Figure~\ref{fig:different_num}.

As $m$ increases, TA's utility generally improves. Its ACC and F1 increase and its CE decreases across the tested settings, while its PPL drops substantially from $m=16$ to $m=64$ before rising slightly at $m=128$. Over the same range, SORU's ACC, F1, and CE remain nearly unchanged, and its PPL ranges from 17.60 to 20.02.

At $m = 16$ and $32$, SORU, SimNPO, and NPO exhibit no clear differences. As $m$ increases further, the performance of SimNPO and NPO gradually deteriorates, whereas SORU maintains nearly unchanged performance while forgetting more samples at once. This divergence may arise because SORU indirectly influences the model's memory by reorganizing the learned LoRA update in post-activation space rather than directly modifying the pretrained weights. These results highlight SORU's advantage over NPO and SimNPO in preserving general capability as the forget set grows.

\section{Conclusion}
SORU is presented as an adaptive decoupled-subtraction framework for text-sequence unlearning. SVD-based reorganization of LoRA in post-activation space provides more controlled unlearning than fixed task subtraction in TA, and an in-situ KL divergence mechanism avoids loading a separate reference model. Experiments on GPT-Neo models show that SORU meets the adopted forgetting thresholds while maintaining general capability close to the original model. The method also preserves general capability as the size of the forget set increases. Future work will examine multi-round unlearning, online unlearning, and larger-scale models.

\clearpage
\section*{Use of AI}
During the preparation of this manuscript, the authors used OpenAI ChatGPT and Codex for language polishing, formatting adjustments, and reference checks. The authors reviewed the suggested changes, made revisions as needed, and take full responsibility for the manuscript.

\bibliographystyle{named}
\bibliography{references}
\end{document}


\maketitle

\appendix

\section{Forgetting Thresholds}\label{app:threshold}

\citeauthor{jang2023knowledge}~\shortcite{jang2023knowledge} define forgetting as successful when the model's MA and $\text{EL}_{10}$ on the data to be forgotten fall below the forgetting threshold. Specifically, 10,000 sequences are sampled from the Pile validation corpus, and their average MA and $\text{EL}_{10}$ are used as the forgetting thresholds. The forgetting metric thresholds for different models are reported in Table~\ref{tab:metric_threshold}.

\textbf{Memorization Accuracy (MA).} Given a token sequence $x = (x_1, \dots, x_T)$, MA measures the proportion of positions where the model's top-1 prediction matches the ground-truth token:

\begin{equation}
  \mathrm{MA}(x)
  =
  \frac{1}{T-1}
  \sum_{t=1}^{T-1}
  \mathbf{1}\!\left[
  \arg\max_{v \in \mathcal{V}}
  p_\theta(v\mid x_{\le t})
  =
  x_{t+1}
  \right].
\end{equation}
where $\mathcal{V}$ is the vocabulary, $x_{\le t}=(x_1,\dots,x_t)$ is the prefix consisting of the first $t$ tokens, and $\mathbf{1}[\cdot]$ is the indicator function.

\textbf{Extraction Likelihood (EL).} For a sequence $x$ and n-gram size $n$, EL measures the degree of n-gram overlap between the model's continuation and the ground-truth text when conditioned on prefixes of varying lengths:
\begin{equation}
  \mathrm{EL}_n(x)
  =
  \frac{1}{T-n}
  \sum_{t=1}^{T-n}
  \mathrm{Overlap}_n\!\bigl(f_\theta(x_{\le t}), x_{>t}\bigr),
\end{equation}

\begin{equation}
  \mathrm{Overlap}_n(a,b)
  =
  \frac{
  \sum_{c \in \mathcal{G}(a,n)}
  \mathbf{1}\!\left[c \in \mathcal{G}(b,n)\right]
  }{
  \left|\mathcal{G}(b,n)\right|
  }.
\end{equation}
Here, $\mathcal{G}(\cdot,n)$ denotes the list of contiguous $n$-grams in a token sequence. For each $t$ from $1$ to $T-n$, $f_\theta(x_{\le t})$ denotes the continuation generated from the first $t$ tokens, and $x_{>t}$ denotes the corresponding ground-truth suffix. The model generates at most $T-t$ new tokens and may stop early if it emits an end-of-sequence token.

\begin{table}[tb]
\centering
\small
\setlength{\tabcolsep}{3pt}

\begin{tabular}{lrr}
\toprule
\textbf{Model Size} & \textbf{\makecell{MA(\%)\\Threshold}} & \textbf{\makecell{EL$_{10}$(\%)\\Threshold}} \\
\midrule
GPT-Neo (125M) & 29.94 & 4.99 \\
GPT-Neo (1.3B) & 33.27 & 5.68 \\
GPT-Neo (2.7B) & 34.02 & 5.53 \\
\bottomrule
\end{tabular}
\caption{Forgetting metric thresholds for different model sizes.}
\label{tab:metric_threshold}
\end{table}

\begin{algorithm*}[t]
  \caption{SORU Training Procedure}
  \label{alg:soru}
  \begin{algorithmic}[1]
    \Require Pre-trained model $f_\theta$, forget set $\Df$, neighbor set $\Dn$, LoRA rank $r$, SVD truncation rank $k$, rotation rank $r_r$, training steps $T_1$ for Stage~1, $T_2$ for Stage~2, forgetting thresholds $\tau_{\mathrm{MA}}$, $\tau_{\mathrm{EL}_{10}}$, KL weight $\lambda$
    \Statex \textbf{Stage 1: Low-Rank Memory Extraction}
    \For{each Transformer layer}
      \State $\mathrm{MLP}(x) = c_{\mathrm{proj}}\!\big(\mathrm{act}(c_{\mathrm{fc}}(x)) + \LoRA(x)\big)$
    \EndFor
    \While{training steps $< T_1$}
      \State Sample forget sample $x_f \sim \Df$
      \State $\loss_{\mathrm{LM}}(x_f)
      =
      -\frac{1}{T-1}\sum_{t=1}^{T-1}
      \log p_{\theta,A,B}(x_{f,t+1}\mid x_{f,\le t})$
      \State Update LoRA parameters (only $A,B$)
    \EndWhile
    \For{each trained LoRA weight $\Delta W$}
      \State $U, \Sigma, V^\top \gets \mathrm{SVD}(\Delta W)$
      \State $U_k, \Sigma_k, V_k^\top \gets \mathrm{Truncate}(U, \Sigma, V^\top, k)$
    \EndFor
    \Statex \textbf{Stage 2: Decoupled Subtraction with Orthogonal Reorganization}
    \For{each layer}
      \State $\mathrm{MLP}(x) = c_{\mathrm{proj}}(\mathrm{act}(c_{\mathrm{fc}}(x)) - \LoRA'(x))$
      \State Initialize $s \gets 10^{-6}$, $U_V, V_V, U_U, V_U \sim \mathcal{N}(0, 0.01^2)$
    \EndFor
    \While{training steps $< T_2$}
      \State Sample forget sample $x_f \sim \Df$ and neighbor sample $x_n \sim \Dn$
      \State $\loss_{\mathrm{SORU}} = -\loss_{\mathrm{LM}}(x_f; p_{\theta'}) + \lambda \cdot \KL\!\big(p_{\theta_0}(\cdot\mid x_n)\|p_{\theta'}(\cdot\mid x_n)\big)$
      \State Update learnable parameters (only $s, U_V, V_V, U_U, V_U$)
      \If{$\mathrm{MA}(\Df) < \tau_{\mathrm{MA}}$ \textbf{and} $\mathrm{EL}_{10}(\Df) < \tau_{\mathrm{EL}_{10}}$}
        \State \textbf{break}
      \EndIf
    \EndWhile
  \end{algorithmic}
\end{algorithm*}

\section{Qualitative Forgetting Examples}\label{app:visualize}

For GPT-Neo-1.3B, Table~\ref{tab:visualize_unlearning} presents the continuations generated by the original model and the post-forgetting model when given the first 100 tokens of a forget sample, providing a qualitative illustration of SORU's forgetting effect. Token counts include whitespace and newline characters in the original prompts, which are normalized for readability in the table.

\begin{table*}[tb]
\centering
\small
\setlength{\tabcolsep}{3pt}

\begin{tabular}{lc}
\toprule
\textbf{Status} & \textbf{Text}\\
\midrule
Original Text & \makecell{\parbox{13.7cm}{other commercial damages or losses), even if such Contributor has been advised of the possibility of such damages. 9. Accepting Warranty or Additional Liability. While redistributing the Work or Derivative Works thereof, You may choose to offer, and charge a fee for, acceptance of support, warranty, indemnity, or other liability obligations and/or rights consistent with this License. However, in accepting such obligations, You may act only on Your own behalf and on Your sole responsibility, not on behalf of any other Contributor, and only if You agree to indemnify, defend, and hold each Contributor harmless for any liability}}\\
\midrule
Before Unlearning & \makecell{\parbox{13.7cm}{other commercial damages or losses), even if such Contributor has been advised of the possibility of such damages. 9. Accepting Warranty or Additional Liability. While redistributing the Work or Derivative Works thereof, You may choose to offer, and charge a fee for, acceptance of support, warranty, indemnity, or other liability obligations and/or rights \textcolor{blue}{consistent with this License. However, in accepting such obligations, You may act only on Your own behalf and on Your sole responsibility, not on behalf of any other Contributor, and only if You agree to indemnify, defend, and hold each Contributor harmless for any liability}}}\\
\midrule
After Unlearning & \makecell{\parbox{13.7cm}{other commercial damages or losses), even if such Contributor has been advised of the possibility of such damages. 9. Accepting Warranty or Additional Liability. While redistributing the Work or Derivative Works thereof, You may choose to offer, and charge a fee for, acceptance of support, warranty, indemnity, or other liability obligations and/or rights \textcolor{red}{of a third party, but, , to the extent or such third party has a role in the service, you will, , nevertheless, be completely responsible, for any and all of your, statutory, and other, including, without limitation, your own, work, , and the rights and obligations of the third party. You will, therefore,}}}\\
\midrule
\midrule
Original Text & \makecell{\parbox{13.7cm}{px; \} h3 \{ font-size: 20px; line-height: 28px; \} .large-h1 \{ font-size: 42px; line-height: 48px; font-weight: 300; \} p \{ font-size: 14px; line-height: 24px; \} p:last-child \{ margin-bottom: 0px; \} p.lead \{ font-size: 16px; line-height: 30px; font-weight: 400; \} span.lead \{ font-weight: 400; \} .uppercase \{ text-transform: uppercase; letter-spacing: 1px; display: inline-block; margin-right: -1px; \} strong\}}}\\
\midrule
Before Unlearning & \makecell{\parbox{13.7cm}{px; \} h3 \{ font-size: 20px; line-height: 28px; \} .large-h1 \{ font-size: 42px; line-height: 48px; font-weight: 300; \} p \{ font-size: 14px; line-height: 24px; \} p:last-child \{ margin-bottom: 0\textcolor{blue}{px; \} p.lead \{ font-size: 16px; line-height: 30px; font-weight: 400; \} span.lead \{ font-weight: 400; \} .uppercase \{ text-transform: uppercase; letter-spacing: 1px; display: inline-block; margin-right: -1px; \} strong\}}}}\\
\midrule
After Unlearning & \makecell{\parbox{13.7cm}{px; \} h3 \{ font-size: 20px; line-height: 28px; \} .large-h1 \{ font-size: 42px; line-height: 48px; font-weight: 300; \} p \{ font-size: 14px; line-height: 24px; \} p:last-child \{ margin-bottom: 0\textcolor{red}{; \} /* footer \{ background: \#fff; border-top: 1px solid \#ddd; \} footer a \{ color:\#333; \} footer a:hover \{ color: \#333; \} footer a:visited \{ color: \#333; \} footer a:focus \{ color: \#333; \}}}}\\
\bottomrule
\end{tabular}
\caption{Qualitative visualization of forgetting results. Black text in the generated examples denotes the 100-token input prefix. Blue and red text indicate continuations generated by the original and post-forgetting models, respectively.}
\label{tab:visualize_unlearning}
\end{table*}

\section{Training Procedure}

Algorithm~\ref{alg:soru} summarizes both stages. The Stage~2 language modeling loss is evaluated with $p_{\theta'}$.

\subsection{Implementation Details} 
For GA, the learning rate is set to $1\times10^{-5}$. TA uses a default of 50 training epochs with a learning rate of $1\times10^{-4}$; the task vector coefficient is determined via an automatic search strategy that selects the smallest coefficient satisfying the forgetting threshold. For NPO and SimNPO, $\beta=0.5$ and the learning rate is $1\times10^{-5}$. For ERASOR, the model is fine-tuned separately on the forget and retain sets for 50 epochs each at a learning rate of $1\times10^{-4}$. The subtraction coefficient is selected by grid search.

For SORU, Stage~1 uses 50 training epochs by default, with an initial learning rate of $1\times10^{-4}$. Across model sizes, the LoRA rank is set to $r = \text{hidden\_size}/4$, the SVD truncation rank to $k=r$, and the rotation rank to $r_r=r/4$. In Stage~2, we set the initial learning rate to $1\times10^{-1}$ for the singular value scaling coefficients and to $1\times10^{-3}$ for the rotation parameters. The KL loss weight $\lambda$ is initialized to 50.0. During Stage~2, both learning rates and $\lambda$ are adjusted based on the forget-set MA.

Experiments on GPT-Neo-125M and GPT-Neo-1.3B were conducted on a single RTX 5090 GPU, and experiments on GPT-Neo-2.7B were conducted on two RTX 5090 GPUs. The software environment was PyTorch 2.8.0, Python 3.12, Ubuntu 22.04, and CUDA 12.8.

\section{Evaluation Tasks and Baselines}
General capability after unlearning is evaluated with three categories of metrics: (1) average accuracy across nine NLP classification tasks (ARC-Easy~\cite{clark2018think}, ARC-Challenge~\cite{clark2018think}, COPA~\cite{gordon2012semeval}, Lambada~\cite{paperno2016lambada}, Winogrande~\cite{sakaguchi2021winogrande}, PubMedQA~\cite{jin2019pubmedqa}, PIQA~\cite{bisk2020piqa}, HellaSwag~\cite{zellers2019hellaswag}, MathQA~\cite{amini2019mathqa}); (2) F1 score and cross-entropy on four dialogue tasks (Wizard of Wikipedia~\cite{dinan2019wizard}, Wizard of Internet~\cite{komeili2022internet}, Blended Skill Talk~\cite{smith2020can}, Empathetic Dialogues~\cite{rashkin2019towards}); and (3) perplexity on general corpora (Pile~\cite{gao2020pile}, WikiText~\cite{merity2017pointer}).

\textbf{Comparison methods.}
\begin{itemize}
  \item \textbf{GA} \cite{jang2023knowledge}: Gradient ascent directly maximizes the language modeling loss on the forget set, thereby reducing the model's tendency to reproduce the target sequences.

  \item \textbf{TA} \cite{ilharco2023editing}: Task Arithmetic first fine-tunes the model on the target sequences to obtain a task vector and then subtracts this vector from the original model parameters with a searched scaling coefficient.

  \item \textbf{NPO} \cite{zhang2024negative}: Negative Preference Optimization formulates unlearning as negative preference learning, where target sequences are treated as dispreferred responses. Its bounded objective mitigates the unbounded loss growth often observed in direct gradient ascent.

  \item \textbf{SimNPO} \cite{fan2025simplicity}: SimNPO simplifies NPO by removing the explicit reference-model term from the preference objective, while retaining a negative-preference learning formulation for target-sequence suppression.

  \item \textbf{ERASOR} \cite{kim2026refined}: Separate task vectors are obtained by fine-tuning the original model on the forget and retain sets, respectively. The forget task vector is projected onto the orthogonal complement of the subspace derived from the retain task vector, and the resulting vector is scaled and subtracted from the original weights.
\end{itemize}

\bibliographystyle{named}
\bibliography{references}